%% file: main.tex
\pdfoutput=1
\documentclass{article}

\PassOptionsToPackage{numbers, compress}{natbib}
\PassOptionsToPackage{table}{xcolor}
\usepackage[preprint]{neurips_2026}

\usepackage[utf8]{inputenc}
\usepackage[T1]{fontenc}
\usepackage[colorlinks=true, linkcolor=blue!55!black, citecolor=blue!55!black, urlcolor=blue!55!black]{hyperref}
\usepackage{url}
\usepackage{booktabs,tabularx,array,makecell}
\usepackage{amsfonts,amsmath,amssymb}
\usepackage{nicefrac}
\usepackage{microtype}
\usepackage{xcolor}
\usepackage{graphicx}
\usepackage{pifont}
\usepackage{pgfplots}
\usepgfplotslibrary{groupplots}
\usetikzlibrary{arrows.meta,calc}
\pgfplotsset{compat=1.18}

\newcommand{\method}{$\Sigma$-0}
\input{experiment_tables}
\newcommand{\cmark}{\textcolor{okGreen}{\ding{51}}}
\newcommand{\xmark}{\textcolor{noRed}{\ding{55}}}

\title{\boldmath \method{}: Learning Humanoid Dexterous Whole-Body Manipulation from Any Demonstration}

\author{%
  \textbf{Sheng Yin$^{1,*}$\hspace{0.65em}Rui Li$^{2,3,*}$\hspace{0.65em}Jiabao Tang$^{1}$\hspace{0.65em}Yingzhu Wang$^{1}$\hspace{0.65em}Hanfang Liang$^{1}$\hspace{0.65em}Qingyao Xu$^{1}$} \\[3pt]
  \textbf{Zibo Zhou$^{1}$\hspace{0.65em}Jiayue Du$^{1}$\hspace{0.65em}Weixin Li$^{2,3}$\hspace{0.65em}Yue Hu$^{4}$\hspace{0.65em}Yunhong Wang$^{2}$\hspace{0.65em}Siheng Chen$^{1,\dagger}$} \\[8pt]
  \textnormal{$^{1}$Shanghai Jiao Tong University \qquad $^{2}$Beihang University} \\[2pt]
  \textnormal{$^{3}$Beijing Zhongguancun Academy \qquad $^{4}$University of Michigan} \\[4pt]
  \textnormal{\footnotesize $^{*}$Equal contribution \qquad $^{\dagger}$Corresponding author} \\[3pt]
  \textnormal{\footnotesize Project page: \url{https://shengyin1224.github.io/sigma0-humanoid/}}
}

\newcommand{\RelatedWorkTable}{%
\begin{table}[t]
\centering
\caption{Interfaces for learning humanoid whole-body manipulation from heterogeneous demonstrations.}
\label{tab:related}
\scriptsize
\setlength{\tabcolsep}{2.5pt}
\begin{tabularx}{\textwidth}{lll>{\raggedright\arraybackslash}X ccccc}
\toprule
& \multicolumn{3}{c}{Action interface} & \multicolumn{2}{c}{Task data} & \multicolumn{3}{c}{Data reuse} \\
\cmidrule(lr){2-4}\cmidrule(lr){5-6}\cmidrule(lr){7-9}
Method & Body action & Hand action & Coupled to & Human & \makecell{Robot\\teleop.} & \makecell{Public\\robot} & \makecell{Cross-ctrl.\\pooling} & \makecell{No local-\\robot demos} \\
\midrule
\grouprow{9}{Controller-native} \\
SONIC VLA~\cite{luo2026sonic} & Motion tokens & Joints & Native controller & \xmark & \cmark & \xmark & \xmark & \xmark \\
KODA~\cite{zhou2026koda} & Controller actions & Joints & Sim controller \& view render & \cmark & \cmark & \xmark & \xmark & \xmark \\
EgoHumanoid~\cite{shi2026egohumanoid} & EE deltas + nav. & Gripper & Hybrid controller \& teleop & \cmark & \cmark & \xmark & \xmark & \xmark \\
\midrule
\grouprow{9}{Hardware-matched} \\
HuMI~\cite{nai2026humi} & Body/EE poses & Gripper & Capture gripper \& camera & \cmark & \xmark & \xmark & \xmark & \cmark \\
HALOMI~\cite{zhao2026halomi} & Head--hand poses & Gripper & Capture gripper \& ctrl.\ CEM & \cmark & \xmark & \xmark & \xmark & \cmark \\
EgoLoAF~\cite{zeng2026egoloaf} & Torso/TCP & Binary grasp & Rendered arm \& affordance & \cmark & \xmark & \xmark & \xmark & \cmark \\
\midrule
\rowcolor{oursPink}\textbf{\method{} (ours)} & Head, root, wrists & Fingertips & None (achieved geometry) & \cmark & \cmark & \cmark & \cmark & \cmark \\
\bottomrule
\end{tabularx}
\tabnote{Whole-body humanoid task-policy methods (excluding upper-body-only interfaces such as HAT~\cite{qiu2025hat}); \xmark{} denotes not demonstrated. \emph{Coupled to} denotes the collection- or deployment-specific dependency that must match or be regenerated across robots, controllers, or data sources. \emph{Public robot} excludes human motion corpora and controller pretraining data; \emph{cross-ctrl.\ pooling} pools robot demos from different controllers into one policy.}
\end{table}}

\newcommand{\MethodOverviewFigure}{%
\begin{figure}[t]
    \centering
    \includegraphics[width=\textwidth]{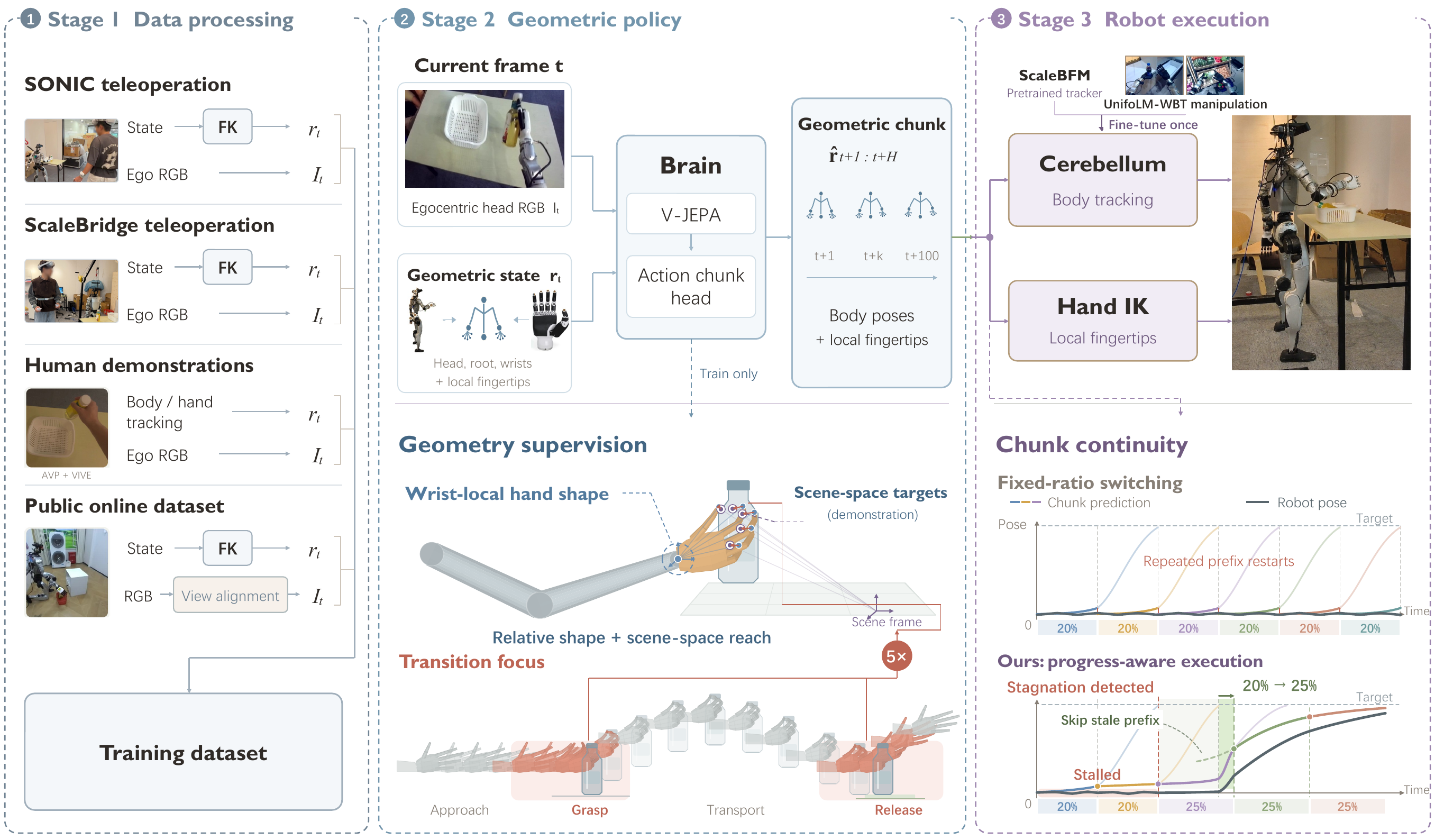}
    \caption{%
    Overview of \method{}.
    Stage 1: every source is converted to achieved geometry $\mathbf r_t$
    (head, root, and wrist poses with wrist-local fingertips) by forward
    kinematics of measured states or by human tracking; images from
    external robot setups are aligned to our head-camera view.
    Stage 2: an ACT-style policy with a frozen V-JEPA encoder predicts a
    100-step geometric chunk from the current head image and geometric
    state. Scene-space fingertip supervision couples wrist and hand
    predictions, with fivefold weighting around grasp and release
    transitions.
    Stage 3: one fixed fine-tuned ScaleBFM controller tracks the body
    references and hand IK tracks the fingertips; progress-aware chunk
    execution maintains chunk continuity via delay-aware matching and
    blending, increasing the minimum execution fraction when progress stalls.}
    \label{fig:sail_overview}
\end{figure}}

\begin{document}

\maketitle

\begin{abstract}
Humanoid demonstrations now come from diverse sources, including
teleoperation through different whole-body controllers, wearable human
motion capture, and public online datasets. However, existing interfaces
tie each demonstration to how it was collected: hardware-matched
geometric interfaces such as UMI transfer across robots only when the
capture gripper and wrist camera are replicated on the robot, while
controller-native interfaces such as SONIC's motion tokens are tied to
their source robot--controller configuration and require frequent
re-adaptation as that configuration changes. This limits direct pooling of
demonstrations across systems. To address this limitation, we present
\method{}, which learns from achieved geometry: head, root, and wrist
poses and ten fingertip positions, computed from measured states by
forward kinematics or from human motion tracking. Each source provides
these labels without matching hardware or converting data into a
controller's action space. To make such lossy labels sufficient,
\method{} supervises fingertips where they act in the scene and executes
predicted chunks continuously under inference and tracking delays,
using one whole-body controller fixed across all tasks and sources. On three local G1 tasks,
adding human demonstrations and a second teleoperation source raises
mean success from 53.3\% to 83.3\% in distribution and from 8.3\% to
61.7\% on objects unseen in the initial teleoperation pool. Policies trained
entirely on public demonstrations achieve 65--100\% success across
five evaluated tasks, including the first stage of a longer sorting
sequence. These results show
that dexterous whole-body demonstrations can be reused across collection
systems without matching hardware or controllers.
\end{abstract}

\begin{figure}[t]
    \centering
    \includegraphics[width=\textwidth]{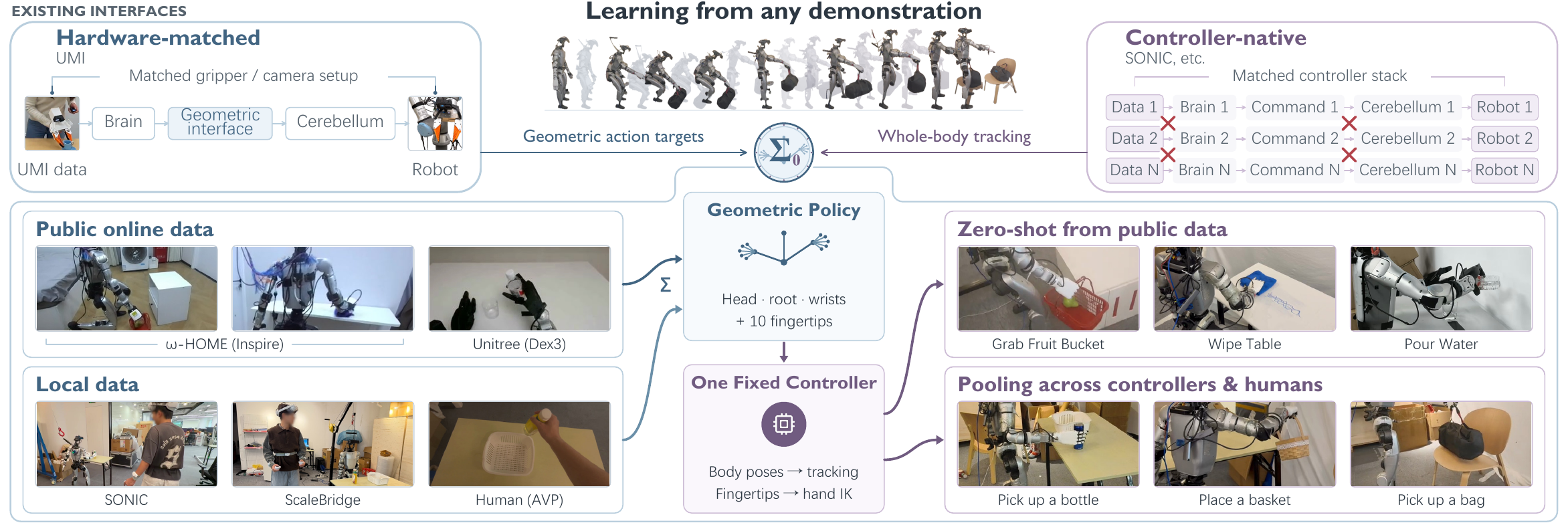}
    \caption{%
        \method{} learns from achieved geometry in demonstrations
        collected by people and by robots using different controllers,
        predicting head, root, wrist, and fingertip targets that one fixed
        whole-body controller and hand IK execute on the target robot.
        Through this shared interface, \method{} transfers zero-shot from
        public online datasets and supports multiple hand morphologies
        (middle row), while pooling local teleoperation and human
        demonstrations (bottom row). The UMI image is from the UMI project.}
    \label{fig:sail_teaser}
\end{figure}

\section{Introduction}

Learning dexterous whole-body manipulation for humanoids requires
demonstrations that couple object interaction with posture and body
motion. Such data are increasingly available from whole-body
teleoperation through controllers such as SONIC and
ScaleBFM~\cite{luo2026sonic,zeng2026scalebfm}, wearable human
capture~\cite{hoque2026egodex,kareer2024egomimic}, and public online
datasets~\cite{li2026omega0,unitree2026unifolm}. Together, these sources
could broaden coverage of tasks, objects, and initial conditions beyond
any single collection effort. Yet combining these datasets remains
difficult because their action representations are not readily
compatible across robot--controller configurations. In practice, two
families of current interfaces connect manipulation policies to
whole-body control, with opposing trade-offs in controller fidelity and
data portability.

\emph{Controller-native interfaces} use the issued commands consumed by a
whole-body controller as the action targets for policy learning. For
example, SONIC uses 64-dimensional quantized motion tokens, while
ScaleBFM's whole-body mode accepts temporal windows of target poses for
14 body links~\cite{luo2026sonic,zeng2026scalebfm}. During closed-loop
teleoperation, operators adjust these commands to compensate for
tracking errors, so the recorded targets encode both task intent and
compensation for the collection controller's behavior. HumanoidArena
demonstrates this dependence through substantial performance drops when
the execution controller is replaced~\cite{wang2026humanoidarena}. Even
updates to the same controller can therefore alter command semantics or
tracking behavior and make previously recorded targets unreliable.
Reusing human demonstrations or public online data is more demanding
still, since they generally lack compatible controller commands.
Existing approaches typically retain a base of matching local
teleoperation demonstrations. To improve policy performance with
external data, they use controller-specific simulation replay or command
optimization to generate compatible additional
supervision~\cite{li2026omega0,zhou2026koda}. This processing must be
revisited as the deployment controller changes.

\emph{Hardware-matched geometric interfaces} instead express actions as
end-effector or keypoint
trajectories~\cite{chi2024umi,nai2026humi,wang2026bifrostumi,zhao2026halomi}.
These representations support transfer between humans and robots, but
their demonstrated portability relies on compatible collection and
execution hardware, including matched grippers and wrist-camera
placement~\cite{chi2024umi,nai2026humi,zhao2026halomi}. Observation and
execution gaps can still substantially degrade performance, requiring
explicit alignment and controller-aware adaptation~\cite{zhao2026halomi}.
Moreover, their gripper-based action spaces represent hand articulation
through opening width and cannot express independent finger motion.
Consequently, these interfaces do not directly support either
dexterous-hand demonstrations or the pooling of dexterous whole-body
data across different robot--controller systems and public datasets.

Both families preserve the collected action specification by matching
one end of the pipeline: controller-native interfaces match the
execution controller, and hardware-matched interfaces replicate the
capture device on the robot. To break this coupling, we propose
\method{}, which matches neither (Fig.~\ref{fig:sail_teaser}). Instead
of issued commands or capture-device poses, \method{} labels every
source with the achieved geometry of body landmarks that all sources can
measure---head, root, and wrist poses and ten fingertip positions---via
forward kinematics of measured states for robots and body and hand
tracking for humans. These achieved-geometry targets provide a shared
action space without retaining controller-specific commands or requiring
matched gripper and camera hardware, allowing demonstrations from
different controllers, human capture, and public online datasets to be
pooled for policy learning. By explicitly including the root pose rather
than relying only on head and hand motion~\cite{qiu2025hat}, the policy
can specify body posture together with dexterous hand actions. This
sparse representation balances whole-body expressiveness with
measurement availability across data sources, without requiring dense
tracking of every limb.

However, unlike those matched pipelines, our shared achieved geometry is
a lossy target. Making this compact representation sufficient for
precise execution on a real robot raises three problems
(Fig.~\ref{fig:sail_overview}). First, the policy must predict this
achieved geometry accurately where and when it matters.
Dexterous interaction requires the fingertips to reach the intended
locations in the scene, particularly during the brief grasp and release
phases that determine task success. \method{} addresses this through
\emph{geometry supervision}, combining scene-space fingertip
supervision with greater emphasis on grasp and release transitions.
Second, the controller must track the sparse references accurately
enough to realize the predicted whole-body behavior. We fine-tune
ScaleBFM~\cite{zeng2026scalebfm} once to support our four-point
reference configuration with centimeter-level tracking accuracy, while
hand inverse kinematics tracks the fingertips. The resulting controller
is general-purpose and shared across all tasks and data sources. Third,
the policy and the controller must stay coordinated. Inference and
tracking delays leave each predicted chunk partly outdated by the time
it is executed, and switching chunks at a fixed ratio causes repeated
restarts and stalls. \method{} adapts chunk progression to the robot's
actual state and blends successive chunks to maintain continuous,
reliable task execution.

Our contributions are:
\begin{itemize}
    \item \textbf{Learning from heterogeneous demonstrations.} We
    introduce a shared representation of achieved body and fingertip
    geometry that pools demonstrations from different controllers and
    human capture without regenerating controller-specific training
    data through replay or optimization. Policies can even be learned
    entirely from public online demonstrations and deployed zero-shot
    on the target robot.

    \item \textbf{Making lossy achieved geometry sufficient for dexterous
    whole-body control.} We combine geometry supervision with
    progress-aware chunk execution to achieve precise fingertip placement
    and continuous task execution from this compact, lossy
    representation, using one fixed, general-purpose controller.

    \item \textbf{Zero-shot transfer and gains from data pooling.} On three
    local tasks, adding human and second-controller demonstrations
    raises mean success from 8.3\% to 61.7\% on objects unseen in the
    initial teleoperation pool and from 53.3\% to 83.3\% in distribution.
    Policies trained solely on public data succeed on all five evaluated
    tasks using Inspire or Dex3 hands, with no local task
    demonstrations.
\end{itemize}

\section{Related Work}

\RelatedWorkTable

\subsection{Controller Interfaces and Data Regeneration}

Whole-body teleoperation
systems~\cite{he2024omnih2o,fu2024humanplus,ben2025homie,ze2025twist,ze2025twist2,li2025clone}
and immersive visual
interfaces~\cite{cheng2024opentelevision,lu2024mobiletelevision}
record demonstrations in the collection controller's command space.
Robot-centric policies predict body/joint
references~\cite{heng2026humdex,liu2026heft} or discrete lower-body
velocity primitives~\cite{shi2026egohumanoid}, whereas learned
interfaces encode commands into controller-specific latents, such as
SONIC's motion tokens~\cite{luo2026sonic,nvidia2026gr00t2}, M3imic's
shared latent space~\cite{lu2026m3imic}, and WholeBodyWAM's
WBC-grounded alignment~\cite{li2026wholebodywam}. Reusing external demonstrations typically relies on
\emph{controller-specific data regeneration}, such as simulation replay
($\omega$-0~\cite{li2026omega0}), command optimization
(KODA~\cite{zhou2026koda}), or closed-loop simulation rollouts into
shared body and hand latents (VioLA~\cite{albaba2026viola}, pooling
human and public robot data for generalist pretraining without local
task demos). Such regeneration requires a matched simulator and
controller interface, struggles with fine hand--object contact
dynamics~\cite{zhou2026koda}, and must be repeated whenever the
controller or hand changes. \method{} instead learns directly from
achieved body and fingertip geometry, avoiding local teleoperation
requirements and controller-specific regeneration.

\subsection{Hardware-Matched Interfaces and Co-Training}

UMI-style interfaces represent actions as end-effector trajectories
and gripper widths with matched capture and robot
hardware~\cite{chi2024umi}, extended to whole-body control by
generating body motion from wrist
trajectories~\cite{ha2024umionlegs,nai2026wbumi}. HuMI, BifrostUMI,
and HALOMI likewise learn sparse body or head--hand references from
robot-free gripper demonstrations, with HALOMI still requiring
controller-aware CEM trajectory
optimization~\cite{nai2026humi,wang2026bifrostumi,zhao2026halomi}.
EgoLoAF~\cite{zeng2026egoloaf} maps chest-mounted human videos to torso,
TCP, and binary grasp targets via robot-arm rendering and online
hand--object affordances (HOA). Shared geometric spaces also support
human--robot co-training~\cite{kareer2024egomimic,qiu2025hat}: HAT
models head, wrist, and fingertip references for upper-body manipulation
while restricting lower-body motion~\cite{qiu2025hat}.
Table~\ref{tab:related} compares whole-body interfaces. \method{}
extends achieved-geometry learning to dexterous whole-body
demonstrations pooled across controllers, human capture, and public
datasets without matched capture hardware.

\subsection{Whole-Body Motion Tracking}

Whole-body trackers execute reference motions while maintaining
balance. BeyondMimic~\cite{liao2025beyondmimic} tracks dense root and
joint trajectories; SONIC~\cite{luo2026sonic} encodes motions into
latent tokens with an optional head--wrist navigation planner; and
ScaleBFM~\cite{zeng2026scalebfm} tracks temporal windows of global
Cartesian poses across eight preset link sets ($\approx 8$\,cm global
keypoint error in simulation). Recent works further improve tracking via online model-based RL
correction (ATLAS~\cite{ren2026atlas}). Separately, SuperMimic
substantially improves controller training efficiency through a
differentiable world model~\cite{liao2026supermimic}. As tracking
algorithms and control interfaces continue to evolve, \method{}'s shared
achieved-geometry representation allows general-purpose execution
controllers to be improved or replaced while preserving the same
demonstration labels.

\section{Method}
\label{sec:method}

\MethodOverviewFigure

\subsection{Shared Achieved-Geometry Representation}
\label{sec:method_setting}
\label{sec:sail_acquisition}

Demonstrations come from sources $\xi\in\Xi$: our robot teleoperation
through collection controllers $C_\xi$, public datasets recorded with
other robot--controller setups, and controller-free human capture.
Each source provides egocentric images $I_t$ and measured states
$\mathbf q^\xi_t$. Instead of issued commands, \method{} labels
every source with its achieved geometry:
\begin{equation}
 \mathbf r_t=\Phi_\xi(\mathbf q^\xi_t)=
 \big(\{(\mathbf p_{b,t},R_{b,t})\}_{b\in\mathcal B},\,
 \mathbf P_{L,t},\,\mathbf P_{R,t}\big),
 \label{eq:sail_reference}
\end{equation}
where $\mathcal B=\{\mathrm{head},\mathrm{root},L,R\}$ contains the head,
root (pelvis), and left/right wrist poses, and
$\mathbf P_{h,t}\in\mathbb R^{5\times3}$ holds the five fingertips of
hand $h\in\{L,R\}$ in its wrist frame. $\Phi_\xi$ applies forward
kinematics for robots and tracking for humans, so labels depend only on
measured states without controller-specific replay or matched hardware.

\noindent\textbf{Robot teleoperation.}
We collect robot demonstrations with SONIC~\cite{luo2026sonic} and with
ScaleBridge, the PICO~4 teleoperation pipeline in
ScaleBFM~\cite{zeng2026scalebfm} that drives the released 14-link tracker
rather than our deployment controller. Forward kinematics uses measured
body and hand joints, and a waist VIVE tracker provides the root pose.

\noindent\textbf{Public datasets.}
The source humanoid's kinematic model defines the same achieved geometry. When
global base translation is absent (as in $\omega$-HOME), we reconstruct
root translation from measured joints and smoothed base quaternions via
stance-foot forward kinematics---switching the anchored sole when the
other foot is lower by $>1.2$\,cm for 2 frames (5-frame hysteresis)---and
recompute head and wrist poses. For the stationary Unitree Pouring
dataset (28 arm and Dex3 hand joints only), we apply forward kinematics
in the G1 URDF with neutral leg and waist joints and fixed head and
root reference poses. Estimated camera parameters align source
images to our head-camera view, and backgrounds are randomized during
training (Sec.~\ref{sec:exp_public}).

\noindent\textbf{Human capture.}
Vision Pro provides screen-recorded first-person images and head, wrist,
and hand tracking; two VIVE trackers provide head and root poses. Head
angular-speed correlation synchronizes the streams, and hand--eye
calibration aligns their frames. Only future action targets are slowed
by $4\times$ linear interpolation to the robot's pace, conditioned on
the single current RGB frame $I_t$ without synthesizing intermediate
frames or cross-embodiment view warping. Rather than explicit body
retargeting that can distort hand--object contacts, a sequence-local
frame with per-embodiment normalization (denormalized with target-robot
statistics at deployment) implicitly bridges human--robot scale
differences while the controller tracks feasible motion.

At deployment, a high-level policy (brain) $\pi$ predicts a chunk
$\widehat{\mathbf r}_{t+1:t+H}$ ($H=100$, $\approx 3.3$\,s at 30\,Hz)
from $I_t$ and $\mathbf r_t$, which one fixed whole-body controller
(cerebellum) $C_d$ executes across all tasks and sources without
requiring it to match any collection controller $C_\xi$. Without
controller-specific compensation, prediction and tracking errors must
together stay within the task's geometric tolerance;
Secs.~\ref{sec:sail_learning},~\ref{sec:sail_tracking},
and~\ref{sec:sail_execution} address prediction accuracy, tracking error,
and their temporal coordination.

\subsection{Geometry-Supervised Policy Learning}
\label{sec:sail_learning}

As shown in Fig.~\ref{fig:sail_overview}, a frozen V-JEPA~2.1
encoder~\cite{methodb_vjepa2026} extracts features from the current RGB
frame $I_t$, and an ACT-style conditional variational
Transformer~\cite{zhao2023act} combines them with $\mathbf r_t$ to
predict the chunk; the latent is set to zero at inference. Body poses
(3D position and 6D rotation) use a sequence frame fixed at the initial
head position and root heading, while fingertips remain wrist-local.
Channel-wise reconstruction with wrist-position weighting, as in
HAT~\cite{qiu2025hat}, does not constrain where the wrist and hand shape
jointly place the fingertips, and uniform supervision dilutes brief
grasp and release transitions. One objective addresses both.

\noindent\textbf{Scene-space fingertip supervision.}
Because grasp targets and placement locations lie in the scene, a correct
wrist-local hand shape still misses them when the wrist translates or
rotates (Fig.~\ref{fig:sail_overview}). We therefore compose each
denormalized fingertip prediction with its predicted wrist pose:
\begin{equation}
 \widehat{\mathbf x}_{h,k,i}
 =\widehat{\mathbf p}_{h,i}
 +\widehat R_{h,i}\widehat{\mathbf P}_{h,k,i},
 \label{eq:sail_scene_tip}
\end{equation}
where $h\in\{L,R\}$, $k\in\{1,\ldots,5\}$, and $i\in\{t+1,\ldots,t+H\}$
index hands, fingertips, and future frames; targets $\mathbf x_{h,k,i}$
are composed identically. In the scene-fixed sequence frame, this couples
wrist translation, wrist rotation, and finger articulation through
fingertip placement.

\noindent\textbf{Transition focus.}
Hand aperture is the mean thumb-to-fingertip distance, smoothed and
normalized by the episode's 10th and 90th percentiles; stable open and
closed states lie above 0.75 and below 0.25. The geometric loss is
\begin{equation}
 \mathcal L_{\mathrm{geo}}
 =\frac{1}{|\Omega|}\sum_{(i,h,k)\in\Omega}
 w_{h,i}\,\ell_{\mathrm{tip}}\!\left(
 \widehat{\mathbf x}_{h,k,i},\mathbf x_{h,k,i}\right),
 \label{eq:sail_geometry}
\end{equation}
where $\Omega$ contains valid frame, hand, and fingertip indices,
$\ell_{\mathrm{tip}}$ is the Smooth-L1 loss with a 1\,cm
quadratic-to-linear threshold, normalized by 1\,cm, and $w_{h,i}=5$ from
0.3\,s before each transition begins until 0.3\,s after it ends, and 1
otherwise. The total objective is
\begin{equation}
 \mathcal L=\mathcal L_{\mathrm{rec}}
 +\lambda_{\mathrm{geo}}\mathcal L_{\mathrm{geo}}
 +\lambda_{\mathrm{KL}}\mathcal L_{\mathrm{KL}},
 \label{eq:sail_objective}
\end{equation}
where $\mathcal L_{\mathrm{rec}}$ is channel-wise reconstruction with
body-pose weighting, $\mathcal L_{\mathrm{KL}}$ is the variational
regularizer with $\lambda_{\mathrm{KL}}=10$, and $\lambda_{\mathrm{geo}}=0.1$.
Geometry supervision affects only training, not outputs or deployment
(ablated in Sec.~\ref{sec:exp_ablation}).

\subsection{Whole-Body Tracking from Sparse References}
\label{sec:sail_tracking}

Achieved geometry becomes executable only when the robot can track it
reliably. We therefore use the policy's geometric interface on the
execution side and address tracking error once for all tasks.

\noindent\textbf{Sparse body references.}
The wrists specify hand placement, the head specifies the egocentric
viewpoint, and the root specifies locomotion and posture that the head
alone cannot determine. These four references retain whole-body intent
without requiring dense limb tracking.

\noindent\textbf{Interface-specific fine-tuning.}
ScaleBFM learns a general whole-body prior from diverse retargeted human
motions~\cite{zeng2026scalebfm}, but its released checkpoint lacks our
four-reference interface and is not tailored to slow, contact-rich
manipulation. We fine-tune it once on task-agnostic real-robot UnifoLM
teleoperation data~\cite{unitree2026unifolm} (disjoint from our
evaluation tasks) to obtain our deployment controller (fine-tuned
ScaleBFM); in simulation under our four-reference interface, it achieves
mean global position errors of 3.52\,cm (left wrist) and 3.51\,cm (right
wrist).

\noindent\textbf{Fingertip-driven hand IK.}
For training-free, low-latency execution that directly matches the
supervised fingertip geometry, we solve hand IK in actuator space. For
the five-finger Inspire hands, six commands $\mathbf u\in[0,1]^6$ map
through a coupling $g$ to twelve joints and through forward kinematics
$F$ to five fingertips. Given the wrist-local target
$\widehat{\mathbf P}_h$, we minimize
\begin{equation}
 E_h(\mathbf u)
 =\|F(g(\mathbf u))-\widehat{\mathbf P}_h\|_F^2
 +\lambda_s\|\mathbf u-\mathbf u_{\mathrm{prev}}\|_2^2
 +\lambda_r\|\mathbf u-\mathbf1\|_2^2
 \label{eq:sail_hand_ik}
\end{equation}
within actuator bounds using warm-started damped least squares
($\lambda_s=10^{-2}$, $\lambda_r=10^{-4}$). The regularizers discourage
abrupt command changes and deviations from the open-hand configuration
$\mathbf u=\mathbf1$. For three-finger Dex3 hands, the ring and pinky
channels are zero-padded and marked invalid in the unified
representation, and the Unitree retargeting controller uses the thumb,
index, and middle fingertip targets to compute seven independently
commanded joint positions per hand. Sec.~\ref{sec:exp_ablation} ablates
the root and five-fingertip interface choices on the real robot.

\subsection{Progress-Aware Continuous Chunk Execution}
\label{sec:sail_execution}

Even with accurate policy predictions, whole-body tracking error can be
comparable to the reference displacement between frequent chunk updates,
causing repeated restarts from a lagging state and stagnation. As shown
in Fig.~\ref{fig:sail_overview}, we continuously connect successive
chunks and extend execution when physical progress lags.

\noindent\textbf{Continuous updates that preserve trajectory progress.}
When replacement is permitted, we discard the new chunk's stale prefix
via observation timestamps ($j_0=\mathrm{round}((t_{\mathrm{now}}-t_{\mathrm{obs}})\cdot\mathrm{fps})$)
and search the next $1$\,s window ($j\in[j_0,\,\min(j_0+\mathrm{fps},H-1)]$)
within a $0.20$\,m root-position gate of the outgoing reference (deferring
if none qualify). We pick $j$ minimizing weighted pose-and-velocity error
across pelvis, head, and wrists against the outgoing reference and
measured state, then smoothly connect the chunks via prefix ramping and
time-domain cross-fading.

\noindent\textbf{Execution extension under insufficient progress.}
Chunk replacement is deferred until played time reaches a minimum
execution fraction $f_{\min}$ (initialized at $0.20$, unless $<0.5$\,s
remains). Over a $4$\,s sliding window of world-frame wrist FK, we
compare median predicted wrist displacement $d_{\mathrm{pred}}$ against
maximum measured travel $d_{\mathrm{real}}$. If
$d_{\mathrm{pred}}\ge 5$\,cm, $d_{\mathrm{real}}\le 2.5$\,cm, and
$d_{\mathrm{real}}/d_{\mathrm{pred}}\le 0.25$ persist for $1$\,s,
$f_{\min}$ increases by $0.05$ (up to $1.0$) until episode reset,
allowing stalled phases to complete. All matching weights and thresholds
are fixed across all tasks, data sources, and controllers.

\input{experiments}

\bibliographystyle{unsrtnat}
\bibliography{references}

\end{document}

%% file: experiment_tables.tex
\newcommand{\NA}{$\times$}
\newcommand{\both}[1]{\multicolumn{2}{c}{#1}}

\newcommand{\TaskA}{Pick up a bottle}
\newcommand{\TaskB}{Place a basket}
\newcommand{\TaskC}{Pick up a bag}
\newcommand{\PubA}{Classify Staplers}
\newcommand{\PubB}{Wipe Table}
\newcommand{\PubC}{Grab Fruit Bucket}
\newcommand{\PubD}{Pour Water}
\newcommand{\PubE}{Move Table}

\newcommand{\tabnote}[1]{\par\vspace{4pt}{\scriptsize\raggedright #1\par}}

\definecolor{grpgray}{HTML}{F2F2F2}
\definecolor{oursPink}{HTML}{FFEAF0}
\definecolor{cmpBlue}{HTML}{EAF4FF}
\definecolor{baseYellow}{HTML}{FFF4D5}
\definecolor{sigmaBar}{HTML}{E8A196}
\definecolor{otherBar}{HTML}{F6DDA6}
\definecolor{okGreen}{HTML}{2E9E4F}
\definecolor{noRed}{HTML}{D0312D}

\newcommand{\grouprow}[2]{\rowcolor{grpgray}\multicolumn{#1}{l}{\textit{#2}}}

\newlength{\mainfirst}
\newlength{\maincell}
\newcolumntype{M}{>{\centering\arraybackslash}p{\maincell}}
\newcommand{\MainReuseTable}{%
\begin{table}[t]
\centering
\caption{Success rate (\%) on three local tasks as demonstration sources are added: $D_0$ = SONIC, $D_1$ = $D_0$ + Human, $D_2$ = $D_1$ + ScaleBridge.}
\label{tab:native}
\footnotesize
\setlength{\tabcolsep}{1.6pt}
\setlength{\maincell}{\dimexpr(\textwidth-\mainfirst-26\tabcolsep)/12\relax}
\begin{tabular}{p{\mainfirst}MMMMMMMMMMMM}
\toprule
& \multicolumn{3}{c}{\textbf{\TaskA}} & \multicolumn{3}{c}{\textbf{\TaskB}} & \multicolumn{3}{c}{\textbf{\TaskC}} & \multicolumn{3}{c}{\textbf{Avg.}} \\
\cmidrule(lr){2-4}\cmidrule(lr){5-7}\cmidrule(lr){8-10}\cmidrule(lr){11-13}
\textbf{Method} & $D_0$ & $D_1$ & $D_2$ & $D_0$ & $D_1$ & $D_2$ & $D_0$ & $D_1$ & $D_2$ & $D_0$ & $D_1$ & $D_2$ \\
\midrule
\grouprow{13}{$D_0$-ID} \\
SONIC-native & 0 & \both{\NA} & \cellcolor{baseYellow}50 & \both{\NA} & \cellcolor{baseYellow}10 & \both{\NA} & \cellcolor{baseYellow}20.0 & \both{\NA} \\
HAT interface & \cellcolor{baseYellow}15 & \cellcolor{baseYellow}10 & \cellcolor{baseYellow}35 & 0 & 0 & 0 & 0 & 0 & 0 & 5.0 & \cellcolor{baseYellow}3.3 & \cellcolor{baseYellow}11.7 \\
\rowcolor{oursPink}\textbf{\method{} (ours)} & \textbf{30} & \textbf{45} & \textbf{90} & \textbf{90} & \textbf{90} & \textbf{100} & \textbf{40} & \textbf{50} & \textbf{60} & \textbf{53.3} & \textbf{61.7} & \textbf{83.3} \\
\grouprow{13}{$D_0$-OOD} \\
SONIC-native & 0 & \both{\NA} & \cellcolor{baseYellow}20 & \both{\NA} & 0 & \both{\NA} & \cellcolor{baseYellow}6.7 & \both{\NA} \\
HAT interface & \cellcolor{baseYellow}\textbf{5} & \cellcolor{baseYellow}10 & \cellcolor{baseYellow}30 & 0 & 0 & 0 & 0 & 0 & 0 & 1.7 & \cellcolor{baseYellow}3.3 & \cellcolor{baseYellow}10.0 \\
\rowcolor{oursPink}\textbf{\method{} (ours)} & 0 & \textbf{45} & \textbf{70} & \textbf{25} & \textbf{55} & \textbf{65} & 0 & \textbf{25} & \textbf{50} & \textbf{8.3} & \textbf{41.7} & \textbf{61.7} \\
\midrule
Training episodes & 50 & 150 & 200 & 50 & 150 & 200 & 50 & 150 & 200 & & & \\
\bottomrule
\end{tabular}
\tabnote{$D_0$-ID: objects seen in $D_0$; $D_0$-OOD: semantically similar objects with different shapes and appearances, absent from $D_0$ and covered in $D_1$ and $D_2$. Each entry uses 20 trials; Avg.\ is the unweighted mean over tasks. Bold marks the best result per split and column (omitted for all-zero columns); yellow shading marks the best baseline. \NA{} denotes an unavailable training configuration.}
\end{table}}

\pgfplotsset{ablbar/.style={
  width=0.268\textwidth, height=2.36cm, scale only axis=false,
  ybar, bar width=5.2pt, bar shift=0pt, ymin=0, ymax=158, ytick={0,50,100},
  xmin=-0.6, xmax=4.6, xtick={0,...,4}, enlarge x limits=false,
  ymajorgrids, grid style={gray!20}, axis line style={gray!60},
  tick style={draw=none}, ylabel={SR (\%)},
  tick label style={font=\fontsize{5.5}{6.5}\selectfont},
  label style={font=\fontsize{5.5}{6.5}\selectfont},
  ylabel shift=-4pt,
  xticklabel style={rotate=30, anchor=north east, inner sep=0.8pt},
  xticklabels={Full, w/o cont., w/o root, w/o tips, w/o geo.},
  nodes near coords, every node near coord/.append style={font=\fontsize{5.5}{6.5}\selectfont, yshift=0pt},
}}
\newcommand{\AblChart}[5]{%
\begin{tikzpicture}[baseline=(current bounding box.center)]
\begin{axis}[ablbar]
\addplot[fill=sigmaBar, draw=none] coordinates {(0,#1)};
\addplot[fill=otherBar, draw=none] coordinates {(1,#2) (2,#3) (3,#4) (4,#5)};
\end{axis}
\end{tikzpicture}}
\newcommand{\rowlabel}[1]{%
\tikz[baseline=(r.center)]\node[inner sep=0pt] (r) {\rotatebox{90}{\fontsize{6.5}{7.5}\selectfont\bfseries #1}};}
\newcommand{\frameimg}[3]{%
\tikz[baseline=(f.center)]\node[inner sep=0pt] (f)
  {\includegraphics[width=#1,height=#2]{figures/experiments/#3.jpg}};}
\newcommand{\localH}{1.72cm}
\newcommand{\successW}{0.335\textwidth}
\newcommand{\failureGap}{2pt}
\newcommand{\failureW}{\dimexpr(\successW-\failureGap)/2\relax}
\newcommand{\failframe}[5]{%
\begin{tikzpicture}[baseline=(f.center)]
\node[inner sep=0pt] (f) {\includegraphics[width=\failureW,height=\localH]{figures/experiments/failure-#1.jpg}};
\begin{scope}[shift={(f.south west)}]
\coordinate (right) at ($(f.south east)-(f.south west)$);
\coordinate (up) at ($(f.north west)-(f.south west)$);
\draw[noRed,thick,x={(right)},y={(up)}] (#2) rectangle (#3);
\end{scope}
\fill[overlay,white,opacity=0.95] (f.north west)
  rectangle ([yshift=-14.5pt]f.north east);
\node[overlay,anchor=base west,inner sep=0pt,font=\fontsize{5.2}{6}\selectfont\sffamily\bfseries]
  at ([shift={(2.2pt,-6pt)}]f.north west) {#4};
\node[overlay,anchor=base west,inner sep=0pt,font=\fontsize{4.9}{5.8}\selectfont\sffamily]
  at ([shift={(2.2pt,-12pt)}]f.north west) {#5};
\end{tikzpicture}}

\newcommand{\LocalAblationFigure}{%
\begin{figure}[t]
\centering
\setlength{\tabcolsep}{1.5pt}
\renewcommand{\arraystretch}{1.0}
\begin{tabular}{@{}c c@{\hspace{4pt}}c@{\hspace{\failureGap}}c@{\hspace{4pt}}c@{}}
& {\scriptsize (a) Successful OOD rollout} &
\multicolumn{2}{c}{\scriptsize (b) Representative failures} &
{\scriptsize (c) Ablation success rate} \\[2pt]
\rowlabel{\TaskA} &
\frameimg{\successW}{\localH}{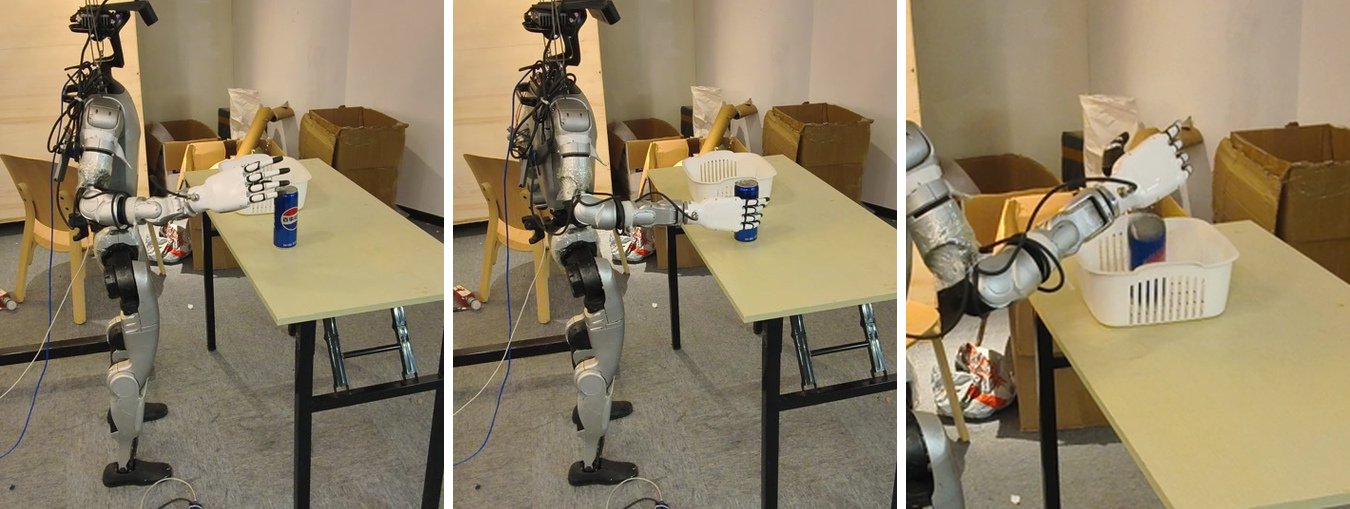} &
\failframe{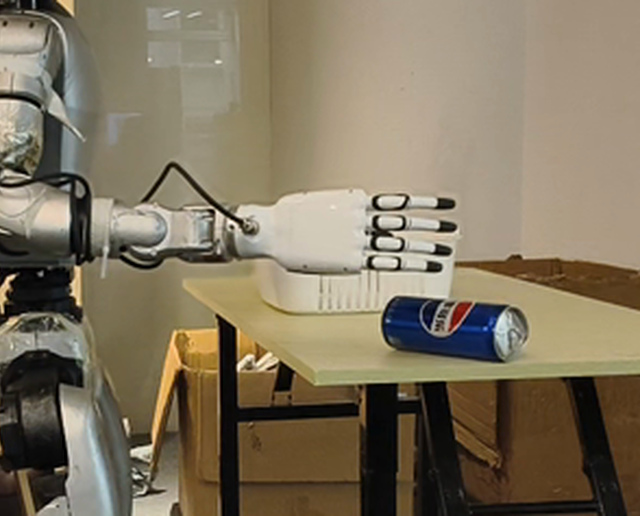}{0.57,0.28}{0.84,0.44}{\method{} ($D_0$)}{OOD bottle tips over} &
\failframe{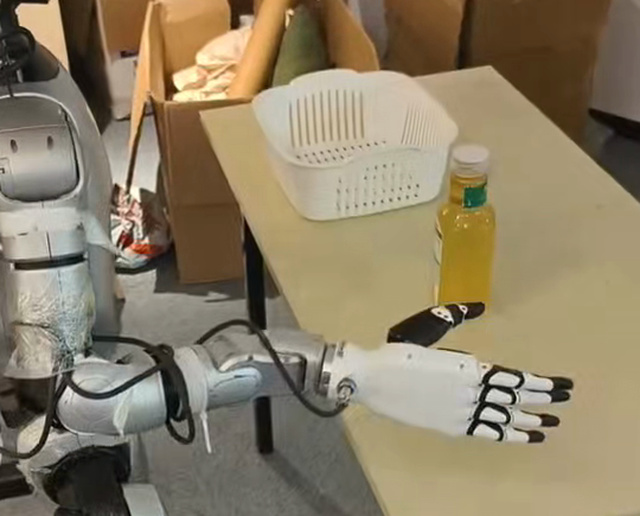}{0.51,0.11}{0.92,0.69}{w/o geometry sup.}{Misses bottle grasp} &
\AblChart{90}{50}{70}{20}{50} \\ \noalign{\vskip 3pt}
\rowlabel{\TaskB} &
\frameimg{\successW}{\localH}{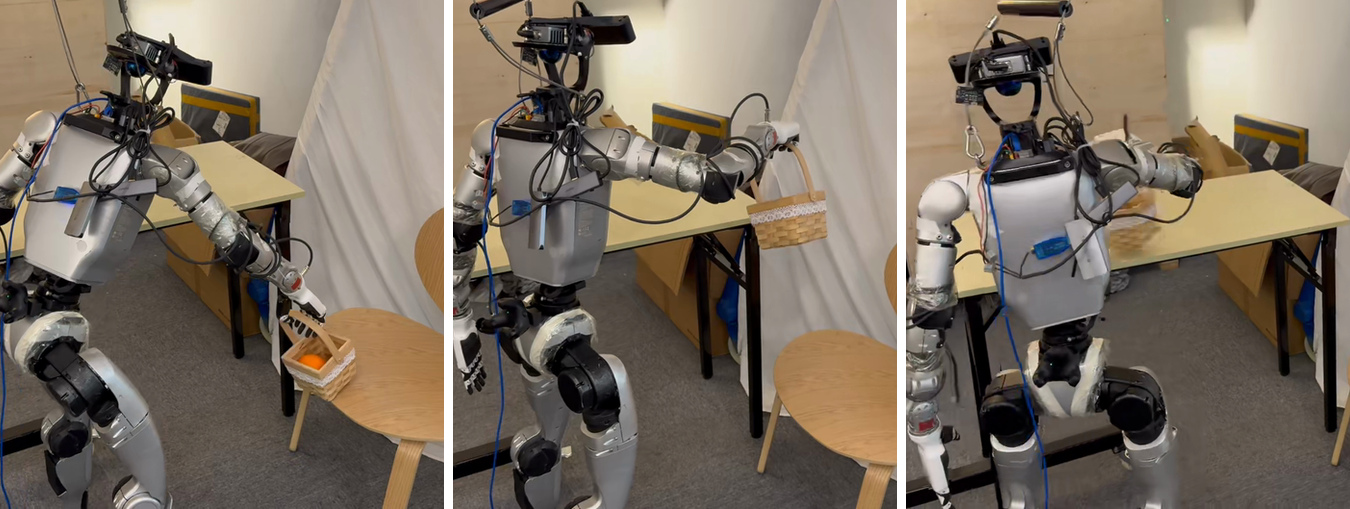} &
\failframe{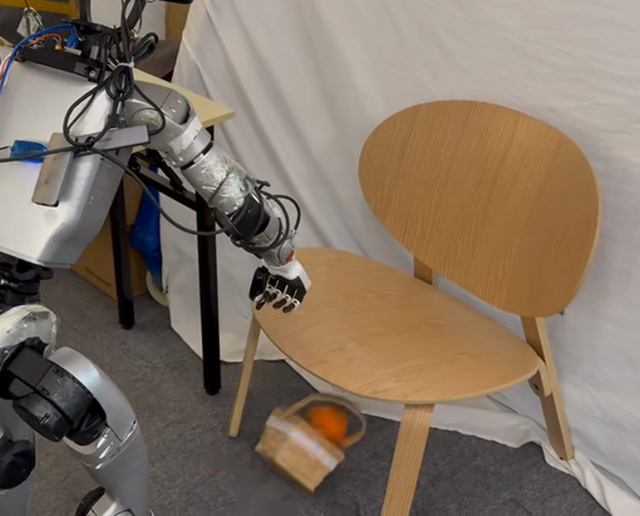}{0.38,0.03}{0.60,0.26}{SONIC-native}{Drops basket to floor} &
\failframe{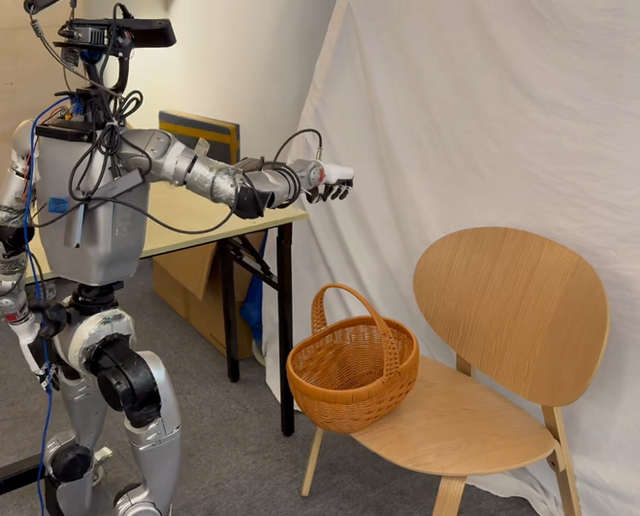}{0.43,0.14}{0.67,0.47}{w/o chunk continuity}{Lifts hand without basket} &
\AblChart{100}{70}{10}{20}{40} \\ \noalign{\vskip 3pt}
\rowlabel{\TaskC} &
\frameimg{\successW}{\localH}{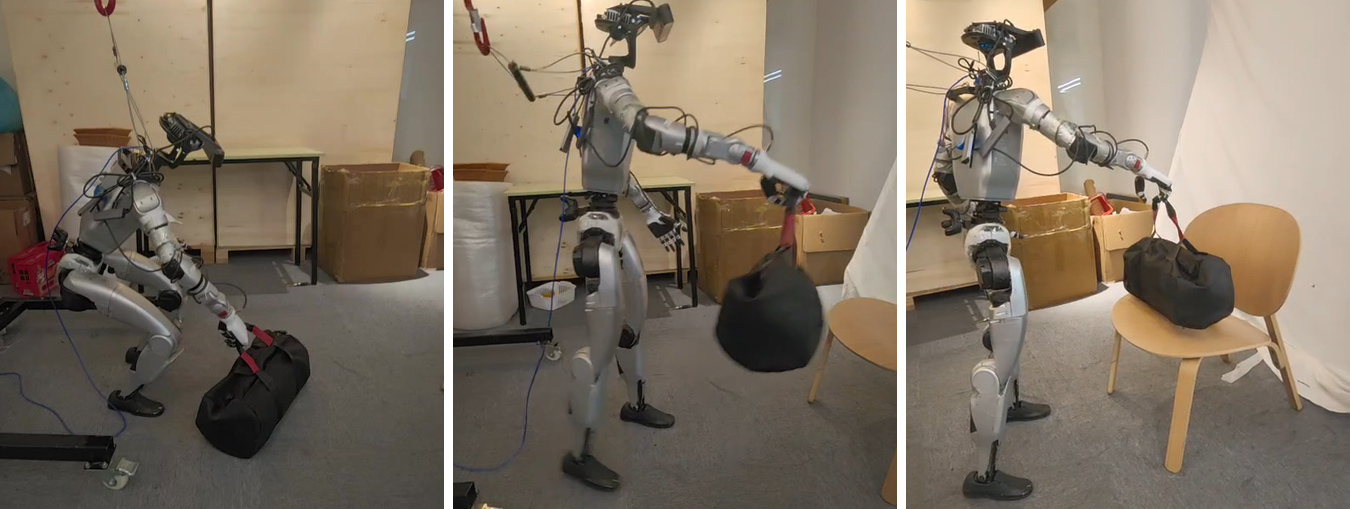} &
\failframe{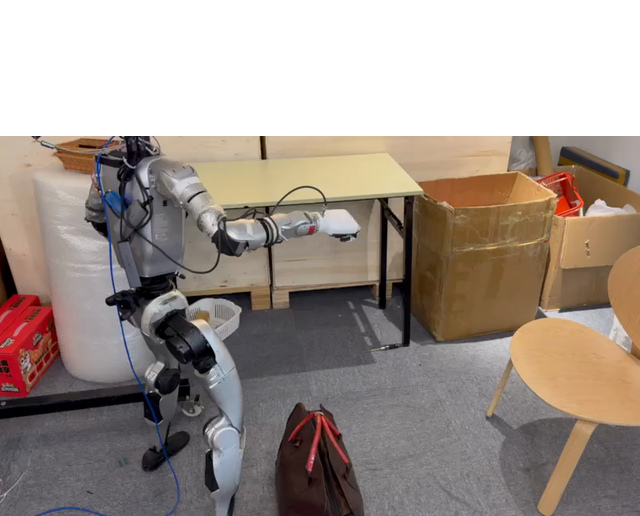}{0.422,0.024}{0.575,0.239}{HAT interface}{Turns away; misses bag} &
\failframe{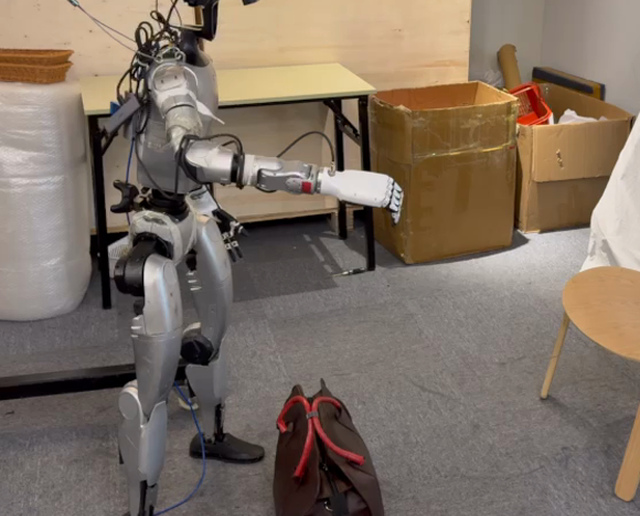}{0.41,0.03}{0.59,0.28}{w/o fingertips}{Misses bag handle} &
\AblChart{60}{50}{0}{0}{40} \\
\end{tabular}
\caption{Local robot trials. (a) OOD successes. (b) Representative failures. (c) $D_0$-ID success rates at $D_2$ (20 trials per variant).}
\label{fig:local}
\end{figure}}

\newcommand{\pubW}{0.184\textwidth}
\newcommand{\pubH}{1.27cm}
\newcommand{\pubframe}[1]{\frameimg{\pubW}{\pubH}{#1}}
\newcommand{\pubsr}[2]{%
  \parbox{\pubW}{\centering
    \setlength{\fboxsep}{1.5pt}%
    \colorbox{oursPink}{\fontsize{6}{7}\selectfont\textbf{\method{}} #1}\\[1.5pt]
    {\fontsize{6}{7}\selectfont SONIC-native #2}%
  }%
}
\newcommand{\pubrowlabel}[1]{%
\tikz[baseline=(r.center)]\node[inner sep=0pt] (r) {\rotatebox{90}{\fontsize{5.8}{6.8}\selectfont\bfseries #1}};}
\newcommand{\PublicTransferFigure}{%
\begin{figure}[t]
\centering
\setlength{\tabcolsep}{1.5pt}
\renewcommand{\arraystretch}{1.0}
\begin{tabular}{@{}c ccccc@{}}
& {\scriptsize\bfseries \PubD} & {\scriptsize\bfseries \PubA}
& {\scriptsize\bfseries \PubB} & {\scriptsize\bfseries \PubC}
& {\scriptsize\bfseries \PubE} \\[2pt]
\pubrowlabel{Public demo} &
\pubframe{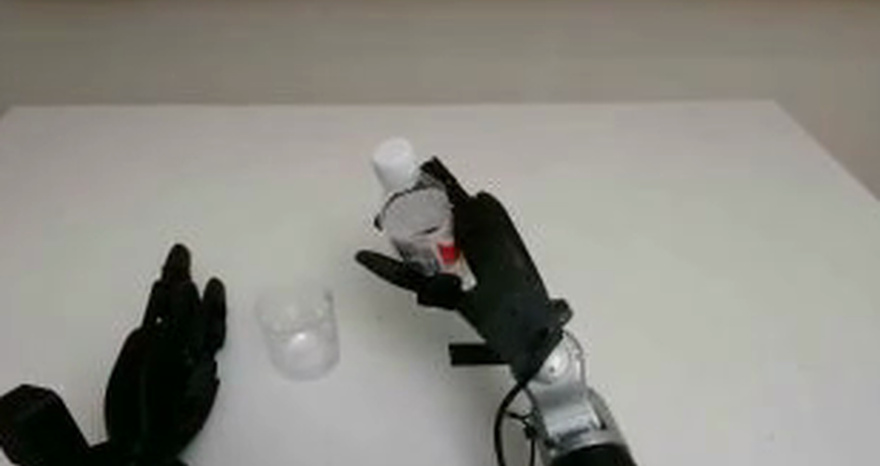} & \pubframe{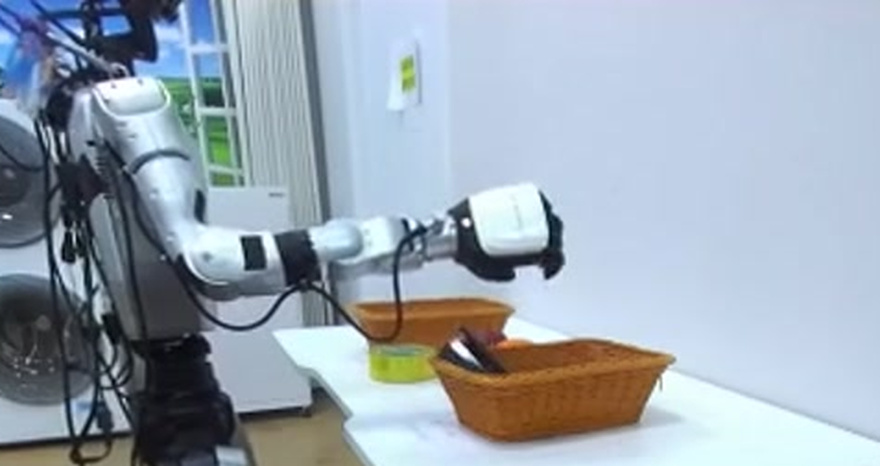} & \pubframe{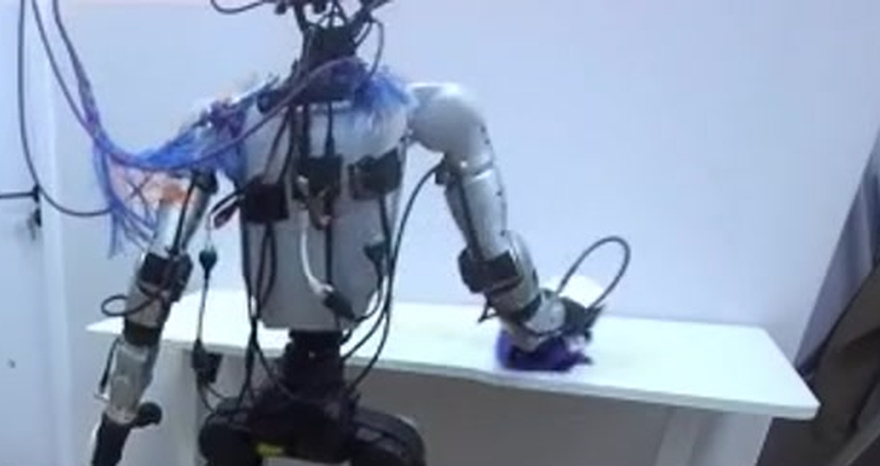}
& \pubframe{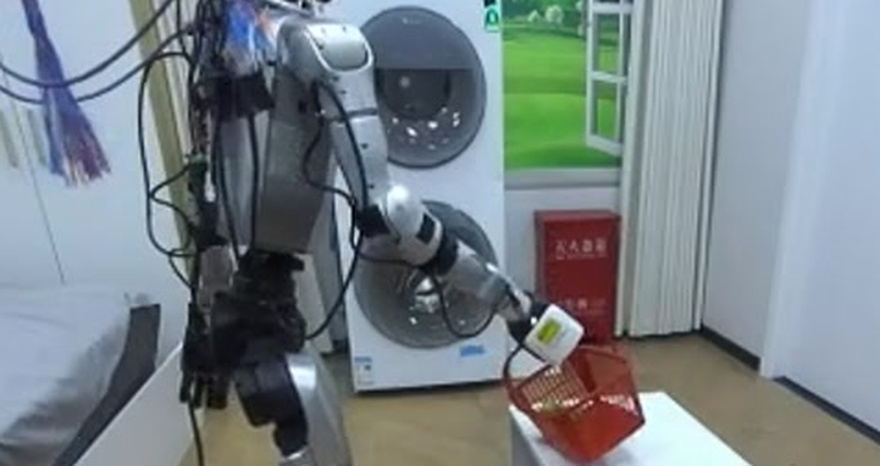} & \pubframe{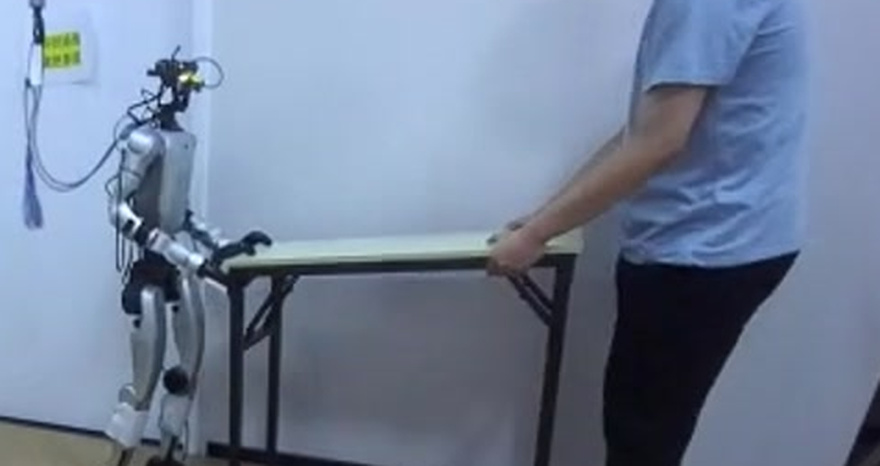} \\[3pt]
\pubrowlabel{\method{} (ours)} &
\pubframe{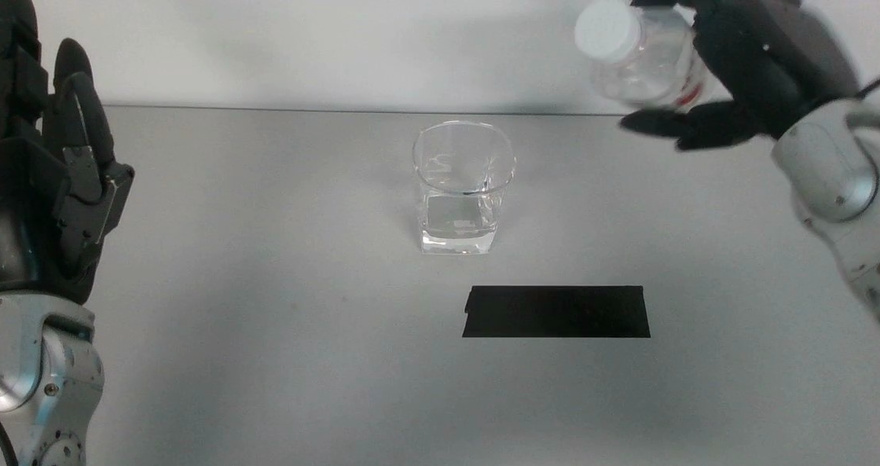} & \pubframe{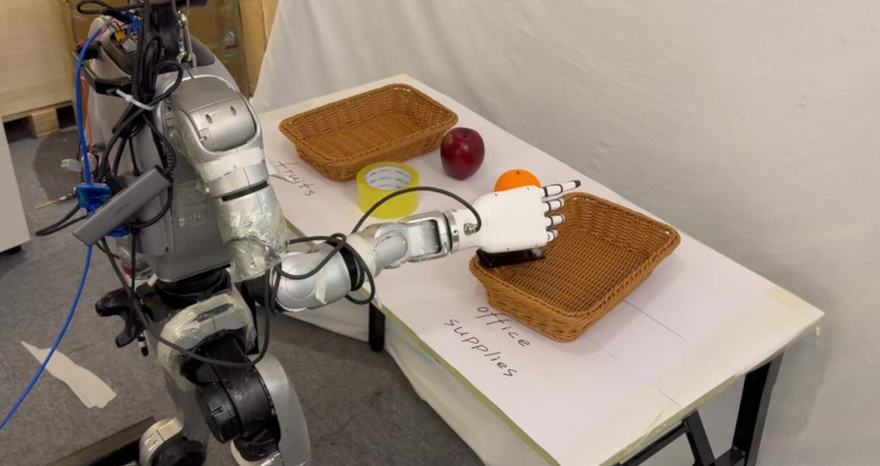} & \pubframe{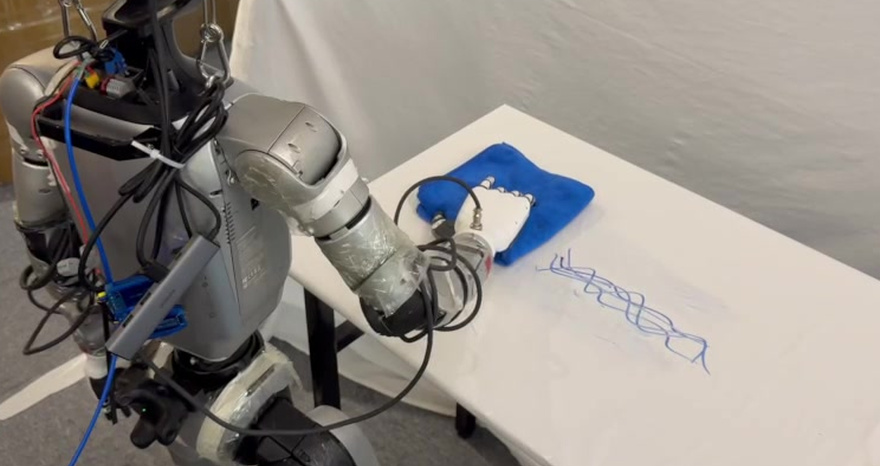}
& \pubframe{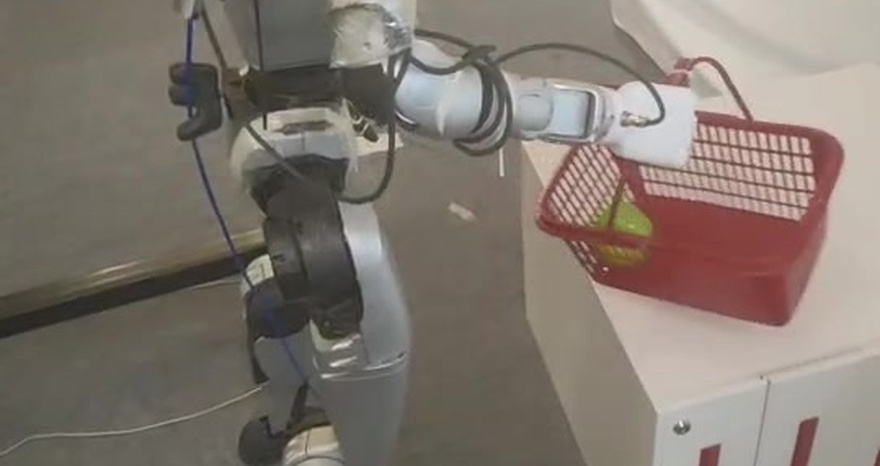} & \pubframe{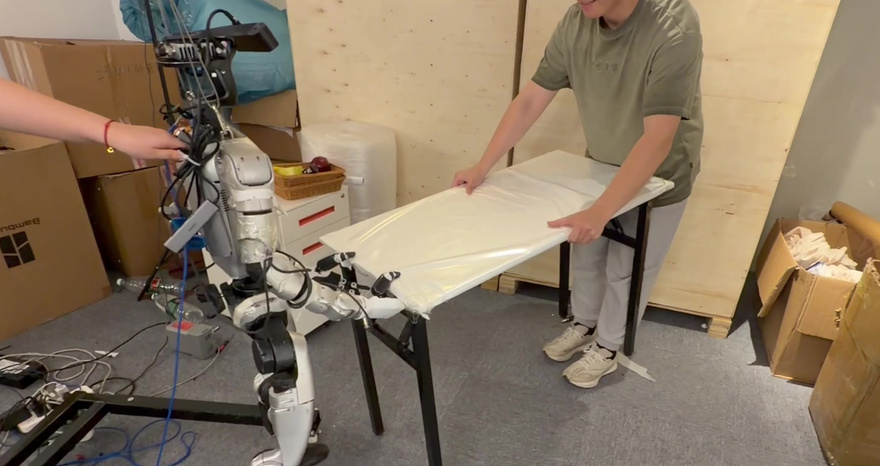} \\[3pt]
& \pubsr{65\%}{\NA} & \pubsr{70\%}{0\%} & \pubsr{100\%}{20\%}
& \pubsr{65\%}{30\%} & \pubsr{70\%}{40\%} \\
\end{tabular}
\caption{Zero-shot transfer from public demonstrations. Both rows use egocentric views for Pour Water and third-person views for the four $\omega$-HOME tasks. Percentages are success rates over 20 trials on our robot. \PubA{} is scored at the first stapler placement. \NA{} denotes an unavailable configuration.}
\label{fig:public}
\end{figure}}

\newcommand{\ControllerTransferTable}{%
\begin{table}[t]
\centering
\caption{Tracker update without policy retraining and chunk-continuity generality on $D_2$ ($D_0$-ID, \%).}
\label{tab:controller_swap}
\footnotesize
\setlength{\tabcolsep}{6pt}
\begin{tabularx}{0.88\textwidth}{Xccc}
\toprule
\textbf{Controller / execution} & \textbf{Bottle} & \textbf{Basket} & \textbf{Avg.} \\
\midrule
\grouprow{4}{Fine-tuned ScaleBFM (default)} \\
w/o chunk continuity & 50 & 70 & 60.0 \\
\rowcolor{oursPink}\textbf{w/ chunk continuity (\method{})} & \textbf{90} & \textbf{100} & \textbf{95.0} \\
\grouprow{4}{Speed-augmented ScaleBFM (no policy retraining)} \\
w/o chunk continuity & 40 & 70 & 55.0 \\
\rowcolor{oursPink}\textbf{w/ chunk continuity (\method{})} & \textbf{80} & \textbf{100} & \textbf{90.0} \\
\bottomrule
\end{tabularx}
\par\vspace{4pt}
\begin{minipage}{0.88\textwidth}
{\scriptsize\raggedright Same $D_2$ \method{} policy and fixed chunk-continuity parameters executed without retraining on two ScaleBFM trackers with distinct fine-tuning recipes (20 trials/cell).\par}
\end{minipage}
\end{table}}

%% file: experiments.tex
\section{Experiments}
\label{sec:experiments}

We evaluate data pooling, zero-shot public-data transfer, and component
ablations across 8 real-world whole-body dexterous tasks, 5 demonstration
sources (SONIC, ScaleBridge, human capture, and two public datasets), and
2 hand morphologies on a Unitree G1 (see supplementary video).

\subsection{Experimental Setup}
\label{sec:exp_setup}

\noindent\textbf{Platform.}
We use a 29-DoF Unitree G1 with a head-mounted ZED~2i camera, primarily
equipped with five-finger Inspire hands; our framework also supports
three-finger Dex3 hands (used in \PubD{}). Our root-localization setup
uses base stations and two VIVE Trackers~(3.0)---one for waist pose and
one for the reference frame (or a single inside-out VIVE Ultimate
Tracker). Policies predict 100-step chunks at 30\,Hz; our fine-tuned
ScaleBFM controller tracks the body references, and hand IK tracks the
fingertips (Sec.~\ref{sec:sail_tracking}).

\noindent\textbf{Demonstration sources.}
We collect robot demonstrations through SONIC~\cite{luo2026sonic} and
through ScaleBridge~\cite{zeng2026scalebfm} with a PICO~4 (using the
released 14-link ScaleBFM tracker, distinct from our deployment
controller). For human demonstrations, an Apple Vision Pro records the
egocentric view and hand motion, aligned with head and waist trackers
(Sec.~\ref{sec:sail_acquisition}). Public sources are
$\omega$-HOME~\cite{li2026omega0} and Unitree's G1 Dex3 Pouring
dataset~\cite{unitreeDex3Pouring}.

\noindent\textbf{Tasks.}
In \emph{\TaskA}, the robot lifts a bottle from a table and releases it
into a bin. In \emph{\TaskB}, it bends to grasp a basket, turns, and
sets the basket on a table. In \emph{\TaskC}, it squats to grasp a bag
on the floor, walks with it, and sets it on a chair. We evaluate five
further tasks using public demonstrations alone
(Fig.~\ref{fig:public}). One has a shortened endpoint, defined in
Sec.~\ref{sec:exp_public}.

\subsection{Same-Task Reuse of Heterogeneous Data}
\label{sec:exp_native}

\MainReuseTable

\noindent\textbf{Protocol.}
For each local task, we start with 50 SONIC episodes ($D_0$, 50 total),
add 100 human demonstrations ($D_1$, 150 total), and add 50 ScaleBridge
episodes ($D_2$, 200 total; Table~\ref{tab:native}). Notably, none of
these sources uses \method{}'s deployment controller ($D_0$ uses SONIC,
$D_1$ adds human capture, and $D_2$ adds ScaleBridge's 14-link tracker,
whereas deployment uses our fine-tuned four-reference ScaleBFM). Rather
than equal-budget single-source collection, this models the practical
regime where native-controller teleoperation is scarce ($D_0=50$) while
human and cross-controller data are more abundant. We evaluate two object
splits: \emph{$D_0$-ID} tests objects seen in $D_0$, whereas
\emph{$D_0$-OOD} tests semantically similar objects absent from $D_0$
and covered in $D_1$ and $D_2$. We score task completion over 20 trials
per entry and report per-task and unweighted mean success rates per
split.

\noindent\textbf{Baselines.}
We compare against two interfaces using the same visual encoder and
policy backbone as \method{}. \emph{SONIC-native} represents
controller-native interfaces: it predicts quantized SONIC motion tokens
and Inspire hand commands executed by the native SONIC controller at the
demonstration cadence. Because these tokens are tied to SONIC's
controller, SONIC-native is restricted to the $D_0$ demonstrations that
carry native token labels. \emph{HAT interface}~\cite{qiu2025hat} pools
the same multi-source geometric demonstrations as \method{} (predicting
head, wrist, and fingertip references while deriving the root target from
the head via a training-set offset), but omits the root reference,
geometry supervision, and chunk continuity; it tests whether pooling
heterogeneous data in geometric space suffices on its own. Both
baselines switch chunks after a fixed number of steps without continuity
blending or progress extension (HAT starts each geometric chunk from the
measured state, whereas SONIC-native replays predicted token sequences).
Controller-specific regeneration methods such as
$\omega$-0~\cite{li2026omega0} and KODA~\cite{zhou2026koda} require
matched local teleoperation and controller-specific simulation and
cannot directly consume our heterogeneous sources.

\LocalAblationFigure

\noindent\textbf{Effect of pooling.}
Mean $D_0$-ID success for \method{} rises from 53.3\% on $D_0$ to
61.7\% on $D_1$ and 83.3\% on $D_2$. The larger gain is on objects
unseen in $D_0$ ($D_0$-OOD), where mean success rises from 8.3\% to
41.7\% to 61.7\%. Bottle and bag OOD success both start at 0\% (e.g.,
\method{} on $D_0$ tips the OOD bottle over in Fig.~\ref{fig:local}(b)).
Adding human demonstrations ($D_1$) introduces those objects with
diverse grasps (45\% and 25\%), and adding ScaleBridge demonstrations
($D_2$) raises them to 70\% and 50\%. Pooling 200 episodes alone does not solve
these tasks: HAT interface uses the exact same $D_2$ pool yet reaches
only 11.7\% ID and 10.0\% OOD, confirming that the gains come from
unlocking heterogeneous sources through \method{}'s interface and
execution design.

\noindent\textbf{Comparison with the baselines.}
Because controller-native tokens cannot absorb the 150 external
demonstrations in $D_1$ and $D_2$, SONIC-native is limited to the
50-episode $D_0$ pool---a low-data regime where fine manipulation is
already demanding even for \method{} (30\% on bottle, 40\% on bag).
Moreover, \emph{\TaskA} requires raising the hand from below the table
edge to align with a narrow cylinder, and \emph{\TaskC} requires
squatting to hook thin floor handles. In our trials, we observe that
SONIC-native replays tokens near the collection cadence without directly
slowing down during fine alignment, which makes precision grasps more
demanding (0\% on bottle and 10\% ID / 0\% OOD on bag), whereas the
wider basket tolerates coarser alignment despite occasional drops
(50\% ID, 20\% OOD; Fig.~\ref{fig:local}(b); mean 20.0\% ID, 6.7\% OOD
vs.\ 53.3\% and 8.3\% for \method{}).

The HAT interface pools multi-source data on the quasi-static tabletop
bottle task (15\% to 35\% ID and 5\% to 30\% OOD from $D_0$ to $D_2$),
yet trails \method{} (90\% ID, 70\% OOD; 10\% vs.\ 45\% on $D_1$ in
both splits) without geometry supervision and chunk continuity
(Sec.~\ref{sec:exp_ablation}). On basket and bag, it records 0\% across
all pools: a head pose leaves the root ambiguous during a bend, squat,
or step (turning away before the handle in Fig.~\ref{fig:local}(b)).

\subsection{Zero-Shot Transfer from Public Demonstrations}
\label{sec:exp_public}

\PublicTransferFigure

\noindent\textbf{Visual alignment and augmentation.}
Each policy in Fig.~\ref{fig:public} is trained solely on public
demonstrations and deployed zero-shot---with zero demonstrations or
fine-tuning on our robot, camera mounting, controller, or workspace,
tested on locally sourced category-matched objects (train/val episodes:
280/31 for \emph{\PubD}, 180/20 for \emph{\PubA}, 168/19 for
\emph{\PubB}, 184/20 for \emph{\PubC}, and 180/20 for \emph{\PubE}). To
bridge camera and scene differences across
public datasets, we apply lightweight offline preprocessing using
Grounding DINO~\cite{liu2024groundingdino} and SAM~2~\cite{ravi2025sam2}
for segmentation. First, we estimate camera parameters by fitting the
segmented ground or tabletop plane with MoGe-2 depth~\cite{wang2025moge2}
against the robot's measured vertical direction, and warp images to our
head-camera view. Second, we track task objects, arms/hands, and the
supporting surface to randomize the background with on-site and
generic scenes plus mild texture augmentation (shared by both methods).

\noindent\textbf{Results and failure analysis.}
For \PubD{}, we map the three Dex3 fingertips (thumb, index, middle)
into the five-finger interface and execute with Dex3 hands, achieving
65\% success on a second hand design. The pouring data lack
SONIC-native's latent action labels and are completely unusable for it.
Because $\omega$-HOME provides SONIC motion-token labels, we also
evaluate SONIC-native on its four tasks. Since our single-frame policy
lacks memory after the first placement, \emph{\PubA} scores the first
half of \emph{Classify Gadgets} (placing the stapler in the bin):
\method{} reaches 70\% vs.\ 0\% for SONIC-native. On \emph{\PubB},
\emph{\PubC}, and \emph{\PubE}, \method{} reaches 100\%, 65\%, and 70\%
vs.\ 20\%, 30\%, and 40\% for SONIC-native (mean: 76.3\% vs.\ 22.5\%).
Notably, SONIC-native occasionally reproduces the demonstrator's
intent---e.g., one-knee kneeling on \emph{\PubC} whereas \method{}
squats on both legs---yet degrades substantially under visual, scene,
and robot shifts. As in Sec.~\ref{sec:exp_native}, replaying tokens near
the demonstration cadence without adaptive slowdown also makes precision
tasks harder, failing all 20 trials on \emph{\PubA}, whereas \method{}
uses progress-aware chunk execution to transfer public demonstrations
zero-shot to our robot.

\subsection{Ablation Study}
\label{sec:exp_ablation}

Fig.~\ref{fig:local}(c) compares each ablation to the full model
(90\%, 100\%, and 60\% on bottle, basket, and bag; 20 trials/variant)
on $D_2$ ($D_0$-ID), left to right:

\ControllerTransferTable

\noindent\textbf{Without chunk continuity.}
Fixed-ratio updates restart from the measured state without delay
trimming or blending (Sec.~\ref{sec:sail_execution}). Tracking lag
repeatedly resets targets near the lagging wrist, stalling fine
alignment and causing abrupt switches or early closing: bottle drops
from 90\% to 50\%, basket from 100\% to 70\% (lifting without the
basket, Fig.~\ref{fig:local}(b)), and bag from 60\% to 50\%.

\noindent\textbf{Tracker update and continuity generality.}
To confirm this gain is not tuned to one checkpoint,
Table~\ref{tab:controller_swap} runs the same $D_2$ \method{} policy
without retraining or retuning on a second ScaleBFM tracker with a
different fine-tuning recipe (100\% four-reference sampling,
$0.25$--$1.25\times$ speed randomization, uniform weights, no reference
noise; lower sim wrist error, $\approx 16\%$ higher jitter). It matches
basket (100\%) and reaches 80\% on bottle (vs.\ 90\% default), while
disabling continuity causes the same 30--40 point drop on both trackers
(50\%/70\% $\to$ 90\%/100\%; 40\%/70\% $\to$ 80\%/100\%).

\noindent\textbf{Without root reference.}
Inferring the root from head pose leaves pelvis height, lean, and yaw
ambiguous during bending, turning, and squatting, destabilizing posture
and reach: tabletop bottle grasping drops from 90\% to 70\%, while
whole-body basket and bag collapse to 10\% and 0\%.

\noindent\textbf{Without fingertips.}
Collapsing ten fingertips to a 1-D thumb--index
aperture~\cite{chi2024umi,zeng2026egoloaf} loses independent finger
curl and thumb opposition for handles and rims, cutting success to
20\%, 20\%, and 0\% (Fig.~\ref{fig:local}(b)).

\noindent\textbf{Without geometry supervision.}
Omitting $\mathcal L_{\mathrm{geo}}$ in~\eqref{eq:sail_objective}
removes both scene-space wrist--fingertip coupling and $5\times$
grasp/release weighting, so small wrist errors shift all five contacts
off the object despite accurate local hand shape, cutting success to
50\%, 40\%, and 40\% (Fig.~\ref{fig:local}(b)).

\section{Conclusion and Future Work}

We presented \method{}, a source-agnostic framework decoupling dexterous
whole-body policy learning from demonstration collection. Unifying
teleoperation across controllers, wearable human capture, and public
datasets via achieved body and fingertip geometry, \method{} combines
geometry supervision with progress-aware chunk execution to drive one
fixed controller across tasks and hands. On a real humanoid, pooling
heterogeneous sources lifts OOD success from 8.3\% to 61.7\% (ID:
53.3\% to 83.3\%), and public-data-only policies reach 65--100\% across
five tasks without local demos.

Looking ahead, optional lower-limb cues (e.g., knees or feet) could
enrich posture control when specific stances such as one-knee kneeling
are desired, while scaling reactive geometric policies to multi-stage
workflows with repeating states motivates coupling \method{} with
temporal memory or a System-2 planner. Finally, as onboard visual or
proprioceptive base tracking matures, our auxiliary VIVE root trackers
can be removed without changing the \method{} interface.